\documentclass[twocolumn,10pt,cleanfoot]{asme2ej}
\usepackage[square,numbers,sort&compress]{natbib}
\usepackage{amsmath,amssymb}
\usepackage{graphicx}
\usepackage{booktabs}
\usepackage{array,tabularx}
\usepackage{multirow}
\usepackage{url}
\usepackage[hidelinks]{hyperref}

\renewcommand{\footnoterule}{\kern-3pt\hrule width .5in height .25pt\kern2.75pt}

\title{IntraRec: Untrained 3D Anomaly Detection via Intra-Instance Structural Recurrence}

\author{Xuanming Cao\affiliation{\parbox[t]{0.48\textwidth}{\centering
    School of Electrical and Information Technology\\
    Yunnan Minzu University\\
    Kunming 650504, China\\
    \href{mailto:xuanming@ymu.edu.cn}{xuanming@ymu.edu.cn}\\
    ORCID iD: \href{https://orcid.org/0000-0003-3032-1027}{0000-0003-3032-1027}}}}

\author{Juan Du\thanks{Corresponding author.}\affiliation{\parbox[t]{0.48\textwidth}{\centering
    Smart Manufacturing Thrust\\
    The Hong Kong University of Science and Technology (Guangzhou)\\
    Guangzhou 511453, China\\[3pt]
    Department of Mechanical and Aerospace Engineering\\
    The Hong Kong University of Science and Technology\\
    Hong Kong SAR 999077, China\\
    \href{mailto:juandu@ust.hk}{juandu@ust.hk}\\
    ORCID iD: \href{https://orcid.org/0000-0002-6018-2972}{0000-0002-6018-2972}}}}

\hypersetup{pdftitle={IntraRec: Untrained 3D Anomaly Detection via Intra-Instance Structural Recurrence}, pdfauthor={Xuanming Cao and Juan Du}}

\begin{document}
\maketitle

\begin{abstract}
\itshape
Industrial 3D anomaly detection methods typically rely on reference samples to learn normality, but collecting such samples can be challenging for new products. Existing zero-shot methods often transfer pretrained knowledge to unseen categories and may also rely on auxiliary training data. We propose IntraRec, an untrained 3D anomaly detection method that characterizes normality through structural recurrence within a single test object, without relying on pretrained models or additional training samples. Our key observation is that normal local structures often have geometrically similar counterparts in other regions of the same industrial component, whereas local anomalies can disrupt this structural consistency. IntraRec combines multi-scale geometric descriptors with region-wise matching (RWM) to obtain spatially diverse evidence of normality. For each query patch, IntraRec excludes the region containing the query anchor and retrieves the closest geometric match from each remaining region. The distances associated with the strongest cross-region matches are aggregated to obtain a patch-level anomaly score, and the resulting scores are mapped back to the original point-cloud resolution. This design reduces trivial support from overlapping neighborhoods and prevents any single region from contributing multiple matches. Experiments on synthetic and real-world point clouds demonstrate the effectiveness of IntraRec in anomaly detection. These results support the use of intra-instance structural recurrence as a reference for normality in training-free industrial inspection.
\end{abstract}

\par\smallskip
\noindent\parbox[t]{\columnwidth}{\textbf{Keywords}\enspace 3D anomaly detection, industrial inspection, point clouds, untrained anomaly detection.}\par

\section{Introduction}
\label{sec:introduction}

Surface anomaly detection is an important part of industrial quality inspection because anomalies can reduce product quality, affect functional performance, and cause financial loss~\cite{cao2025adcs}. Manual inspection remains common in manufacturing, but its efficiency and consistency are affected by labor intensity, operator subjectivity, and visual fatigue~\cite{du2025survey}. Automated vision-based inspection therefore provides a scalable and repeatable means of assessing surface quality in industrial production~\cite{lin2025multimodal,du2022tensor}.

Most vision-based inspection systems operate on two-dimensional images, which do not directly capture depth and can be less effective for complex product geometries~\cite{ntoulmperis2025inline,wang2023mvgcn}. In contrast, 3D point clouds preserve surface shape and spatial information, providing direct geometric evidence for detecting and localizing structural deviations~\cite{bergmann2022mvtec3d,lin2025multimodal}. These capabilities have made 3D point-cloud anomaly detection an important task for industrial quality inspection~\cite{du2025survey}. Accordingly, this work focuses on detecting geometric anomalies in 3D scans of industrial components.

\begin{figure}[t]
    \centering
    \includegraphics[width=0.9\columnwidth]{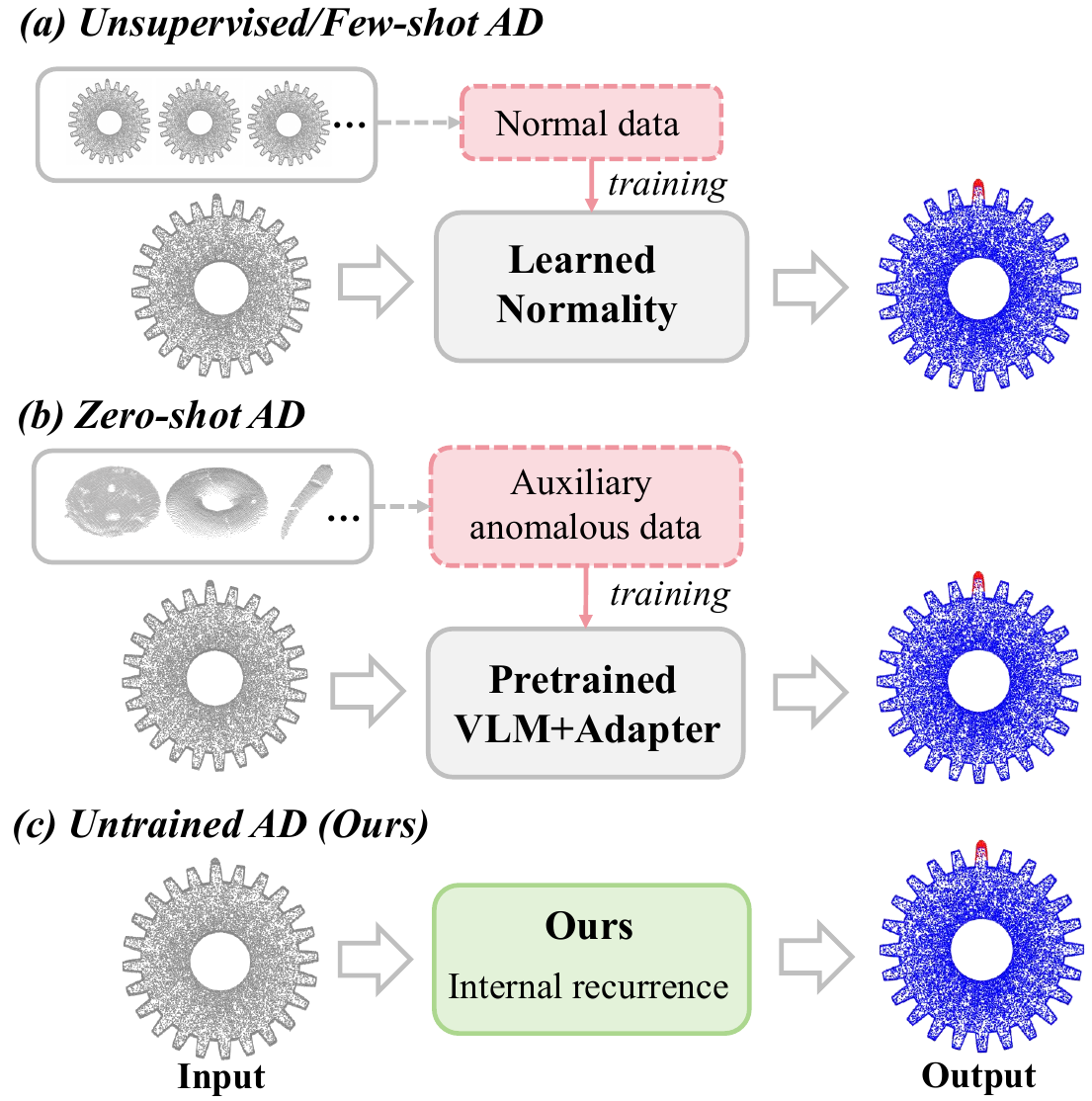}
    \caption{Comparison of the sources of normal evidence across anomaly detection settings. (a) Unsupervised and few-shot methods use target-category normal samples. (b) Zero-shot methods rely on externally pretrained models and may additionally use auxiliary data. (c) IntraRec derives normality from structural recurrence within the test object.}
    \label{fig:motivation}
\end{figure}

Industrial anomalies are rare and diverse, making representative anomalous samples difficult and expensive to collect and annotate~\cite{lin2025multimodal}. Consequently, anomaly detection is commonly formulated around obtaining a representation of normality and identifying observations that deviate from it~\cite{du2025survey}. Existing approaches differ mainly in the amount and source of normal evidence available. Conventional unsupervised methods learn normality from normal training samples through feature distribution modeling, memory banks, reconstruction, or teacher--student learning~\cite{roth2022patchcore,bergmann2023deepdescriptors,horwitz2023btf,zavrtanik2024cheatingdepth}. Few-shot methods reduce this requirement to a small set of normal reference samples~\cite{jeong2023winclip}. Zero-shot methods instead infer anomalies from prior knowledge encoded in pretrained models; representative vision-language model (VLM) approaches align visual or geometric features with text prompts describing normal and anomalous states~\cite{jeong2023winclip,zhou2024pointad}. Figure~\ref{fig:motivation} summarizes these differences and contrasts them with the intra-instance evidence used by our method, \emph{IntraRec}.

Although they use no target-category training samples, existing zero-shot methods can still depend on pretrained representations and cross-dataset learning. Methods based on Contrastive Language--Image Pre-training (CLIP) inherit vision-language knowledge learned from large-scale image--text data~\cite{radford2021clip}, while PointAD further optimizes learnable prompts using auxiliary point clouds~\cite{zhou2024pointad}. Consequently, their deployment still requires externally trained models and, in some cases, an additional offline training stage. In this work, we study \emph{untrained 3D anomaly detection}, a training-free zero-shot setting that uses neither pretrained models nor any additional training samples. However, the few existing untrained methods primarily address simple reference surfaces, limiting their applicability to complex and more general industrial components~\cite{tao2025pointSGRADE}. This limitation motivates the central research question of this work: can a single test object provide sufficient internal evidence for detecting anomalies on more complex and general industrial surfaces?

\begin{figure*}[t]
    \centering
    \includegraphics[width=\textwidth]{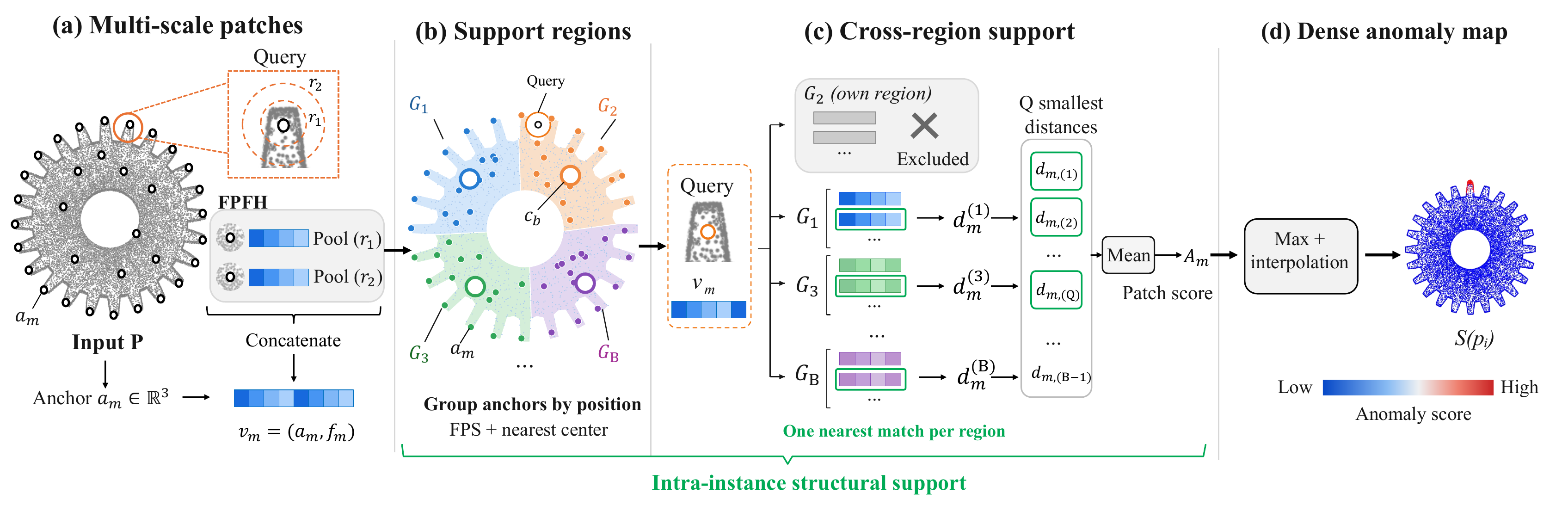}
    \caption{Overview of IntraRec. (a) Multi-scale geometric descriptors represent local patches. (b) Patch anchors are partitioned into spatial support regions. (c) Each region outside the query's own region provides its nearest geometric match; the $Q$ smallest matching distances are averaged to obtain the patch anomaly score. (d) Maximum aggregation and interpolation produce the dense point-wise anomaly map.}
    \label{fig:overview}
\end{figure*}

Many industrial components exhibit geometric regularity and structural redundancy arising from repeated functional elements, such as gear teeth and cooling fins. Within an anomaly-free component, local geometric patterns often have similar counterparts elsewhere in the same object, whereas local anomalies can disrupt this structural consistency. Based on this observation, IntraRec (Fig.~\ref{fig:overview}) characterizes normality through \emph{intra-instance structural recurrence}: regions with strong geometric support from recurring structures within the test object are considered more likely to be normal, whereas regions with weak support receive higher anomaly scores. Each test object therefore provides its own evidence of normality, enabling the inspection of new products without a separate stage for reference data collection or model training. This self-contained estimate of normality is particularly relevant to cold-start inspection in small-batch production and during rapid product changeovers, where reference datasets of normal samples may be unavailable for new product variants.

To implement this idea, we represent the input point cloud as a set of multi-scale local geometric patches and partition the corresponding anchors into spatially distributed support regions. Region-wise matching (RWM) excludes the region containing the query anchor to reduce trivial matches between nearby overlapping patches and retains at most one match from each remaining region to ensure spatially diverse support. The distances associated with the strongest cross-region matches are aggregated to obtain a patch-level anomaly score, with lower scores indicating stronger structural recurrence and higher scores indicating weaker geometric support.

Experiments on controlled synthetic data and two real-world industrial datasets show that IntraRec achieves the highest dataset-average area under the receiver operating characteristic curve (AUROC) and average precision (AP) among the evaluated methods that produce continuous anomaly scores. Controlled ablation studies further examine the individual contributions of query-region exclusion and one-match-per-region selection to the performance of RWM.

Our main contributions are as follows:
\begin{itemize}
    \item We propose IntraRec, an untrained 3D anomaly detection method that derives evidence of normality from intra-instance structural recurrence without relying on pretrained models or additional training samples.
    \item We introduce RWM, which excludes the region containing the query anchor to reduce trivial local matches and retains at most one match from each remaining region to obtain spatially diverse support for anomaly detection.
    \item We demonstrate the effectiveness of IntraRec through experiments on synthetic geometries and real-world industrial scans. The simple, untrained pipeline and interpretable geometric matching offer practical value for industrial inspection in scenarios where training data are scarce.
\end{itemize}
\section{Related Work}
\label{sec:related_work}

\subsection{Unsupervised 3D Anomaly Detection}

Unsupervised 3D anomaly detection assumes access to normal samples from the target category and identifies deviations from the normal patterns established using these samples~\cite{bergmann2022mvtec3d,du2025survey}. Feature-based methods characterize normality using either handcrafted geometric descriptors or pretrained encoders. BTF~\cite{horwitz2023btf} stores Fast Point Feature Histogram (FPFH)~\cite{rusu2009fpfh} descriptors extracted from normal point clouds in a memory bank and computes anomaly scores based on the distances between test features and stored reference features. M3DM~\cite{wang2023m3dm} and Shape-Guided~\cite{chu2023shapeguided} extend memory-based anomaly detection to multimodal representations by integrating geometric and appearance information through separate or coupled memory banks. CPMF~\cite{cao2024cpmf} renders point clouds from multiple viewpoints and uses pretrained image features to complement local 3D descriptors, whereas G2SF~\cite{tao2025g2sf} introduces a geometry-guided fusion mechanism to integrate modality-specific anomaly scores.

Teacher--student methods characterize normality through feature agreement rather than explicit feature retrieval. 3D-ST~\cite{bergmann2023deepdescriptors} trains a student network on normal point clouds and detects anomalies based on discrepancies between student and teacher representations, whereas AST~\cite{rudolph2023ast} introduces an asymmetric architecture to enhance the discrepancy signal for anomaly detection. Reconstruction-based methods learn to reconstruct normal geometry and use reconstruction errors as evidence of anomalies~\cite{zavrtanik2024cheatingdepth}. IAENet~\cite{cao2026iaenet} combines pretrained 2D experts with dedicated 3D experts to exploit complementary geometric representations. Despite differences in feature representation and anomaly scoring, these methods rely on normal samples from the target category to establish a reference for normality, requiring category-specific reference data when applied to new categories.

\subsection{Few-Shot and Pretrained Zero-Shot 3D Anomaly Detection}

Few-shot 3D anomaly detection reduces the number of target-category reference samples required to establish normality. Cross-Modal Feature Mapping~\cite{costanzino2024cfm} learns mappings between RGB and 3D representations from normal samples and evaluates few-shot performance by restricting the number of available normal samples. CLIP3D-AD~\cite{zuo2024clip3dad} further adapts pretrained vision-language representations using a small set of normal samples and synthetic anomalies while aggregating multi-view renderings of the corresponding point clouds. Although these methods reduce the amount of normal data required, their predictions remain dependent on reference samples from the target category.

Pretrained zero-shot methods eliminate the need for target-category training samples by transferring anomaly knowledge acquired from external data. A common strategy is to project point clouds into multi-view images, enabling CLIP~\cite{radford2021clip} to process 3D observations within its pretrained image--text representation space. PointAD~\cite{zhou2024pointad} combines point-level and pixel-level representations and optimizes learnable prompts using auxiliary point clouds. MVP-PCLIP~\cite{cheng2026mvppclip} converts point clouds into multi-view depth maps and introduces learnable visual prompts and adaptive textual prompts. As an alternative to projection-based approaches, Back to Point (BTP)~\cite{li2026back} directly processes point clouds using a pretrained point-language model and aligns patch features at multiple levels of granularity and geometric descriptors with textual representations through joint learning on auxiliary point clouds. Align3D-AD~\cite{bai2026align3dad} further leverages RGB observations from auxiliary categories to align features extracted from rendered views with the RGB semantic space before learning modality-specific prompts. In these methods, \emph{zero-shot} refers to the absence of training samples from the target category rather than the absence of prior learning, as the detectors still rely on pretrained representations, auxiliary datasets, or offline adaptation.

\subsection{Untrained 3D Anomaly Detection}

Untrained 3D anomaly detection~\cite{cao2025adcs,tao2025pointSGRADE} derives evidence of anomalies without training a detector on separate samples or adapting pretrained representations. One line of research uses a nominal CAD model as a reference and measures geometric deviations after aligning the observed point cloud with the reference model. Engineering-informed registration~\cite{decker2020registration} and hierarchical registration~\cite{delacalle2024registration} facilitate scan-to-model comparisons for 3D-printed parts and long products, respectively. Although these methods provide an explicit reference for normal geometry, their applicability depends on the availability of a suitable nominal model and sufficiently accurate registration.

Methods that do not require a nominal CAD model instead estimate normal geometry directly from the observed point cloud. Plane-fitting methods~\cite{tang2009flatness} identify points that deviate substantially from a fitted reference surface, whereas region-growing methods~\cite{jovancevic2017airplane} detect anomalies based on discontinuities in local normals and curvature. FPFH-based local geometric analysis~\cite{miao2022turbine} has also been used to characterize turbine-blade surfaces. For unstructured manufacturing point clouds, B-spline surface modeling~\cite{tao2023fabricated} and graph-based sparse learning in PointSGRADE~\cite{tao2025pointSGRADE} extend reference estimation beyond planar surfaces. These methods primarily address geometries with planar, smooth, or otherwise prescribed reference surfaces.

3D-ADCS~\cite{cao2025adcs} extends untrained anomaly detection to complex axisymmetric components by segmenting aligned surface profiles and separating low-rank geometric structure from sparse anomalies. However, this profile-based representation relies on axial symmetry and similarity across cross-sectional profiles, limiting its applicability when these assumptions are not met. In contrast, IntraRec derives evidence of normality from recurring local structures across spatially distinct regions of the test object. Rather than prescribing a global reference surface, IntraRec assesses whether each local structure receives sufficient geometric support from other regions within the same instance.

In summary, existing 3D anomaly detection methods often rely on normal reference samples, pretrained representations, or nominal CAD models. Untrained methods that operate on individual scans typically impose specific geometric assumptions, such as surface smoothness or axial symmetry. IntraRec instead establishes an internal reference for normality through intra-instance structural recurrence, extending untrained anomaly detection to industrial components with recurring local structures that are not necessarily smooth or axisymmetric.
\section{Method}
\label{sec:method}

\subsection{Problem Formulation and Method Overview}

Let $\mathcal{P}=\{p_i\}_{i=1}^{N}$ denote the point cloud of a test object, where $N$ is the number of input points and $p_i\in\mathbb{R}^{3}$. The objective is to assign a scalar anomaly score $S(p_i)$ to each point, with higher scores indicating greater deviations from the geometric structures supported within the object. We consider the untrained 3D anomaly detection setting, in which the detector processes each test object independently without learning from target-category reference samples or auxiliary training samples and without relying on pretrained representations.

IntraRec derives evidence of normality from structural recurrence within $\mathcal{P}$. The underlying hypothesis is that normal local structures are likely to have geometrically similar counterparts across multiple spatially separated regions of the same object. Local anomalies are expected to disrupt this recurrence and therefore receive weaker cross-region support. This formulation does not require geometric structures to recur throughout the entire object. Instead, it assesses whether a query patch receives sufficient geometric support from a subset of spatially distinct regions.

As illustrated in Fig.~\ref{fig:overview}, IntraRec first constructs multi-scale local geometric patches and partitions the corresponding anchors into spatially distributed support regions. For each query patch, IntraRec independently identifies the closest geometric match within each region other than the region containing the query anchor. The distances associated with the strongest cross-region matches are aggregated to obtain a patch-level anomaly score. The resulting patch-level scores are then mapped back to the original point-cloud resolution.

\subsection{Multi-Scale Local Geometric Representation}

We first remove differences in global translation and scale. Let $\mu=\frac{1}{N}\sum_{i=1}^{N}p_i$ denote the centroid of the point cloud, and let
\begin{equation}
    s_{\mathrm{span}}=\max_{k\in\{1,2,3\}}
    \left(\max_i p_{i,k}-\min_i p_{i,k}\right)
\end{equation}
denote the maximum coordinate span. Here, $p_{i,k}$ denotes the $k$-th Cartesian coordinate of point $p_i$. The full-resolution normalized point cloud is given by
\begin{equation}
    \hat{\mathcal{P}}=\{\hat{p}_i\}_{i=1}^{N},
    \qquad
    \hat{p}_i=\frac{p_i-\mu}{s_{\mathrm{span}}}.
\end{equation}
For real-world scans, we apply principal component analysis (PCA) alignment to the full-resolution normalized point cloud before subsampling. In the subsequent formulation, $\hat{\mathcal{P}}$ and $\hat{p}_i$ refer to the point cloud and point coordinates in the resulting common coordinate frame. Patch processing is performed on a working point cloud $\tilde{\mathcal{P}}=\{\tilde{p}_i\}_{i=1}^{N_w}$ obtained from $\hat{\mathcal{P}}$ after downsampling, if required, where $N_w$ denotes the number of points in the working point cloud. When downsampling is unnecessary, $\tilde{\mathcal{P}}=\hat{\mathcal{P}}$. All subsequent patch construction and geometric matching operations are performed on $\tilde{\mathcal{P}}$. The full-resolution and working point clouds remain in the same coordinate frame throughout geometric matching and score interpolation.

We define $\operatorname{Norm}(v)=v/\max(\lVert v\rVert_2,\epsilon)$ as the $\ell_2$ normalization operator, with $\epsilon=10^{-12}$. For each point in the working point cloud, we compute and normalize a 33-dimensional FPFH~\cite{rusu2009fpfh} descriptor:
\begin{equation}
    \phi_i=\operatorname{Norm}\!\left(\operatorname{FPFH}(\tilde{p}_i)\right)
    \in\mathbb{R}^{33},
\end{equation}
which captures angular relationships between local surface normals. As a handcrafted geometric descriptor, FPFH enables comparisons between structurally similar regions without requiring a learned encoder.

We select $M$ spatially distributed patch anchors $\mathcal{A}=\{a_m\}_{m=1}^{M}\subseteq\tilde{\mathcal{P}}$ using farthest point sampling (FPS). Given a set of radii $\mathcal{R}=\{r_\ell\}_{\ell=1}^{L}$, where $L$ is the number of scales, we define the neighborhood of anchor $a_m$ at scale $r_\ell$ as
\begin{equation}
    \Omega_{m}^{(\ell)}=
    \left\{i:\lVert\tilde{p}_i-a_m\rVert_2\leq r_\ell\right\}.
\end{equation}
The corresponding patch descriptor is obtained by pooling the point-level features within this neighborhood, followed by normalization:
\begin{equation}
    z_m^{(\ell)}=\operatorname{Norm}\!\left(\operatorname{Pool}
    \left(\{\phi_i:i\in\Omega_m^{(\ell)}\}\right)\right).
\end{equation}
The descriptors across all scales are then concatenated and normalized to obtain the final patch representation:
\begin{equation}
    \bar{f}_m=z_m^{(1)}\oplus\cdots\oplus z_m^{(L)},
    \qquad
    f_m=\operatorname{Norm}(\bar{f}_m).
\end{equation}
Here, $\oplus$ denotes feature concatenation. Each pair $v_m=(a_m,f_m)$ represents a local patch, and $\mathcal{V}=\{v_m\}_{m=1}^{M}$ denotes the complete set of patches.

\subsection{Construction of Spatially Distinct Support Regions}

Direct nearest-neighbor (NN) matching over $\mathcal{V}$ may produce trivial matches because nearby anchors often have overlapping neighborhoods and highly correlated descriptors. To reduce the influence of spatial proximity on the estimation of structural recurrence, IntraRec partitions the anchors into $B$ spatial support regions. We select support centers $\mathcal{C}=\{c_b\}_{b=1}^{B}\subseteq\mathcal{A}$ from the patch anchors using farthest point sampling. The region index assigned to anchor $a_m$ is defined as
\begin{equation}
    b_m=\arg\min_{b\in\{1,\ldots,B\}}
    \lVert a_m-c_b\rVert_2.
\end{equation}
The set of patch indices assigned to center $c_b$ is given by
\begin{equation}
    G_b=\{m\in\{1,\ldots,M\}:b_m=b\},
    \qquad b=1,\ldots,B,
\end{equation}
and the complete partition is denoted by $\mathcal{G}=\{G_1,\ldots,G_B\}$.
This partition determines which candidates are excluded and how the remaining candidates are grouped for matching. To reduce trivial support from nearby overlapping patches, we exclude the region containing the query anchor. The remaining regions serve as separate candidate pools for RWM.

\subsection{Region-Wise Matching (RWM) and Structural Support Scoring}

\begin{figure}[t]
    \centering
    \includegraphics[width=\columnwidth]{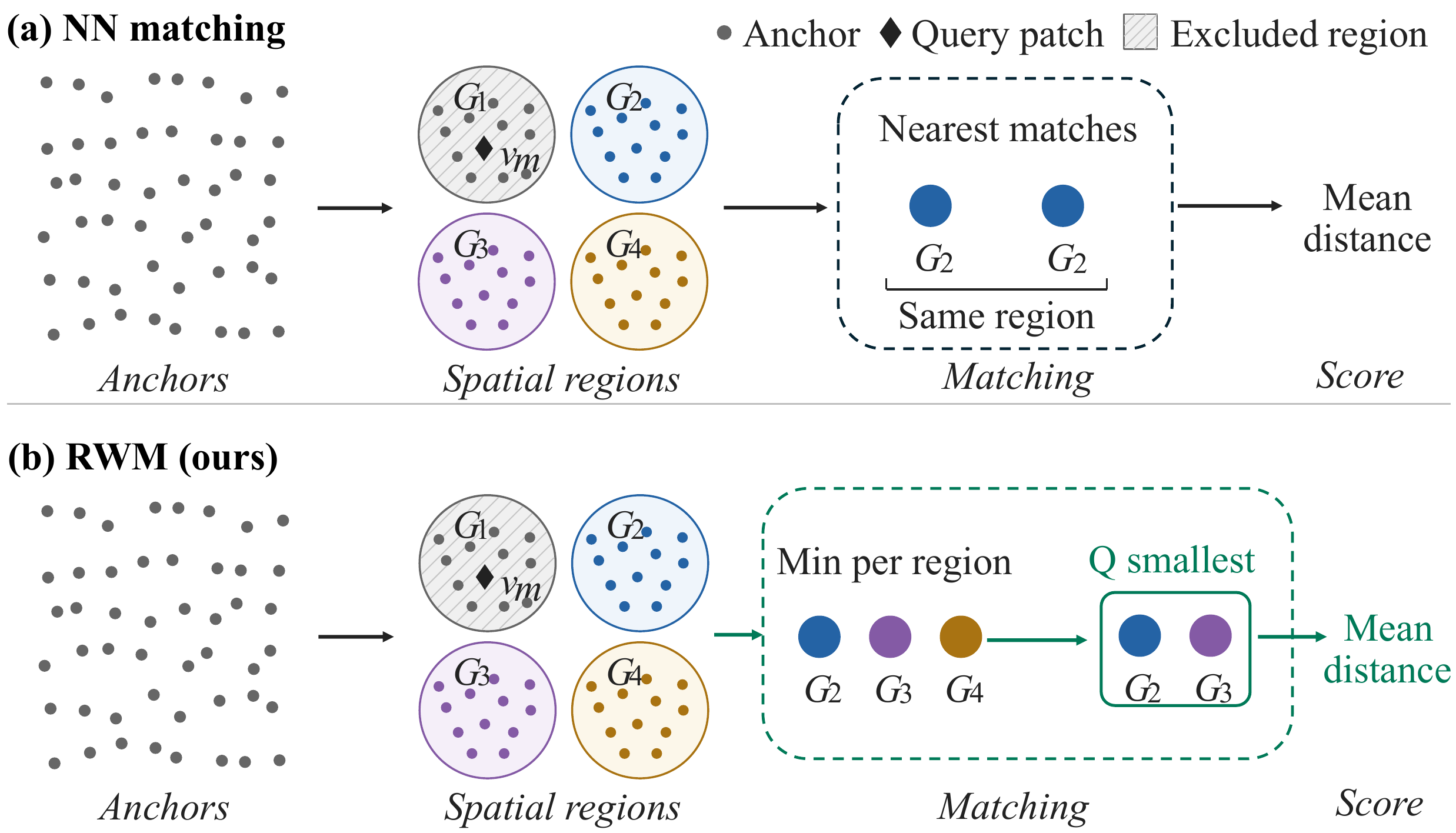}
    \caption{Comparison of matching strategies under a shared anchor partition. (a) NN matching may select multiple patches from the same region. (b) RWM selects the nearest match in feature space from each remaining region and averages the $Q$ smallest regional distances. The diamond represents the query patch $v_m$, and the region containing the query anchor is excluded in both branches. Four regions and $Q=2$ are used for illustration. Circles indicate region membership, and colors distinguish spatial regions rather than anomaly labels.}
    \label{fig:region_matching}
\end{figure}

Global nearest-neighbor matching over eligible candidate patches may select multiple similar patches from the same region, allowing a single local structure to contribute multiple matches. RWM instead selects the closest geometric match from each remaining region before comparing the resulting regional supports, as illustrated in Fig.~\ref{fig:region_matching}. Given a query patch $v_m$ and a region $b\neq b_m$, the index of the selected patch and the corresponding matching distance are defined as
\begin{equation}
    \begin{aligned}
        j_m^{(b)}&=\arg\min_{j\in G_b}\lVert f_m-f_j\rVert_2,\\
        d_m^{(b)}&=\lVert f_m-f_{j_m^{(b)}}\rVert_2.
    \end{aligned}
\end{equation}
A small $d_m^{(b)}$ indicates that region $G_b$ contains a patch that closely matches the query in feature space. Each remaining region contributes one candidate, preventing multiple patches from the same region from occupying more than one support slot. The resulting regional distances form the structural support profile
\begin{equation}
    \mathbf{d}_m=\left[d_m^{(b)}\right]_{b\neq b_m}.
\end{equation}

A local geometric pattern may recur in only a subset of the regions within an object. For example, a functional element may recur along the exterior without having geometrically similar counterparts near the center of the object. Aggregating the matching distances from all other regions could therefore combine meaningful geometric matches with matches from geometrically dissimilar regions. Instead, we sort the regional matching distances in ascending order:
\begin{equation}
    d_{m,(1)}\leq d_{m,(2)}\leq\cdots\leq d_{m,(B-1)},
\end{equation}
and retain the $Q$ smallest distances, which correspond to the strongest regional supports, where
\begin{equation}
    Q=\left\lceil\rho(B-1)\right\rceil,
    \qquad \rho\in(0,1].
\end{equation}
Here, $\lceil\cdot\rceil$ denotes the ceiling function, which returns the smallest integer greater than or equal to its argument. The parameter $\rho$ controls the fraction of the $B-1$ other regions whose best matches contribute to anomaly scoring. A smaller $\rho$ allows a local structure to receive support from fewer regions, whereas a larger value generally requires broader structural recurrence across the object. The patch-level anomaly score is defined as the mean of the selected regional matching distances:
\begin{equation}
    A_m=\frac{1}{Q}\sum_{q=1}^{Q}d_{m,(q)}.
\end{equation}
This score quantifies the geometric dissimilarity between the query patch and its closest counterparts across the selected spatially distinct regions. Under the structural recurrence hypothesis, recurring local structures are expected to yield multiple small matching distances and a low $A_m$, whereas local structures with insufficient cross-region support tend to receive higher anomaly scores.

\subsection{Dense Point-Level Anomaly Mapping}

We first propagate the patch-level anomaly scores to the points covered by the corresponding patches. Let $\Omega_m=\{i:\lVert\tilde{p}_i-a_m\rVert_2\leq r_{\mathrm{map}}\}$ denote the set of point indices covered by anchor $a_m$, where the propagation radius $r_{\mathrm{map}}$ is set to the larger patch radius in our main experiments. For each covered point, we assign the maximum anomaly score among all patches containing that point:
\begin{equation}
    s(\tilde{p}_i)=\max_{m:i\in\Omega_m} A_m.
\end{equation}
Points not covered by any patch are assigned a score of zero. This maximum aggregation preserves high anomaly responses from individual patches in overlapping neighborhoods. We then apply instance-wise min--max normalization to the resulting point-wise scores and denote the normalized scores by $\bar{s}$.

We subsequently interpolate the normalized scores from the working point cloud to the original point-cloud resolution. For an original point $p_i$, let $\mathcal{N}_i$ denote the indices of the five nearest working points to $\hat{p}_i$. The final point-wise anomaly score is computed using inverse-distance weighting:
\begin{equation}
    \begin{aligned}
        S(p_i)&=
        \frac{\displaystyle\sum_{j\in\mathcal{N}_i}w_{ij}\bar{s}(\tilde{p}_j)}
        {\displaystyle\sum_{j\in\mathcal{N}_i}w_{ij}},\\
        w_{ij}&=\frac{1}{\max(\lVert\hat{p}_i-\tilde{p}_j\rVert_2,\epsilon)}.
    \end{aligned}
\end{equation}
The final output $\{(p_i,S(p_i))\}_{i=1}^{N}$ is a dense point-wise anomaly map, with each anomaly score derived exclusively from geometric evidence within the corresponding test object.
\section{Experiments}
\label{sec:experiments}

We evaluate anomaly detection on synthetic geometries and scanned industrial components.

\subsection{Experimental Setup}

\textbf{Synthetic data.} We construct five synthetic geometries: a cube (Cuboid), a simplified gear (Gear), a surface with alternating raised and recessed strips (Ridge), a bidirectional sinusoidal surface (Sine), and a torus (Torus). Table~\ref{tab:synthetic_settings} summarizes the geometric configurations, point counts, and anomaly parameters for all five categories. For each category, we first sample points from the base surface and then introduce a single anomaly using the corresponding operation specified in the table. We keep the base geometry parameters fixed within each category, set the surface sampling seed to 0, and generate 30 instances per category using anomaly seeds 0--29, yielding a total of 150 samples. Anomaly locations and lateral scales vary across instances, with the scale parameters sampled from the intervals specified in Table~\ref{tab:synthetic_settings}.

\begin{table*}[t]
\centering
\caption{Synthetic data generation settings. Dimensional values are given in model coordinates before normalization. Sine uses local flattening with Gaussian height noise; the other categories use truncated Gaussian displacements. $h$ denotes the fixed displacement amplitude, $\sigma$ the Gaussian width, $a$ the circular support radius, and $d$ the Torus dent-size parameter defined using a local metric-weighted angular distance. For Sine, $z'$ is the replacement height within the anomaly region.}
\label{tab:synthetic_settings}
\small
\setlength{\tabcolsep}{4pt}
\renewcommand{\arraystretch}{1.18}
\begin{tabularx}{\textwidth}{@{}l>{\raggedright\arraybackslash}Xr>{\raggedright\arraybackslash}p{84pt}>{\raggedright\arraybackslash}p{119pt}@{}}
\toprule[1pt]
Category & Base geometry & Points & Local anomaly & Anomaly parameters \\
\midrule
Cuboid & Cube with side length 1 & 60,000 & Inward normal dent & $h=0.08$\newline $\sigma\in[0.042,0.078]$ \\
\addlinespace[3pt]
Gear & 24 teeth with piecewise-linear radial transitions; tip/root/bore radii 0.8/0.65/0.25; thickness 0.2 & 60,000 & Radial bump or dent\newline(equal probability) & $h=0.06$\newline $\sigma\in[0.0175,0.0325]$ \\
\addlinespace[3pt]
Ridge & 10 alternating strips (5 raised); width 0.05; length 0.5; height difference 0.04 & 120,000 & Top-surface bump along $+z$ & $h=0.06$\newline $a\in[0.0126,0.0234]$\newline $\sigma=a/2.5$ \\
\addlinespace[3pt]
Sine & $10\times10$ sinusoidal-product cells; amplitude 0.04; period 0.05 in both directions & 120,000 & Local flattening & $a\in[0.0126,0.0234]$\newline$z'\sim\mathcal{N}(0,0.0008^2)$ \\
\addlinespace[3pt]
Torus & Major radius $R=1$; minor radius $r=0.3$ & 60,000 & Inward normal dent & $h=0.08$\newline $d\in[0.035,0.065]$ \\
\bottomrule[1pt]
\end{tabularx}
\end{table*}

During data generation, we add isotropic Gaussian noise to the point coordinates, with a standard deviation of 0.0008 for Sine, Ridge, and Cuboid and 0.0005 for Gear and Torus. Ground-truth labels are derived directly from the anomaly-support mask, with affected points labeled as anomalous and all remaining points labeled as normal. Finally, each anomalous point cloud is centered and normalized by its maximum coordinate span without altering the point-wise labels.

\textbf{Real-world data.} Our evaluation focuses on untrained anomaly detection in industrial components with repeated or similar local structures, consistent with the assumption described in Section~\ref{sec:method}. We evaluate industrial point clouds from two publicly available datasets, Forge~\cite{jian2026forge} and MulSen-AD~\cite{li2025mulsen}. The selected categories exhibit repeated facets or similar surface regions distributed around a ring or cylinder, providing local geometric counterparts within individual objects. For Forge, we evaluate 160 anomalous point clouds from five categories: Flat Washer, Hex Nut, Rivet Nut, Spring Washer, and Wing Nut. For MulSen-AD, we use the point-cloud modality and evaluate 58 anomalous objects from three categories: Flat Pad, Nut, and Plastic Cylinder.

\textbf{Comparison methods.} We compare IntraRec with four baselines: FPFH-based local geometric analysis~\cite{miao2022turbine}, region growing~\cite{jovancevic2017airplane}, PointSGRADE~\cite{tao2025pointSGRADE}, and the VLM-based zero-shot method PointAD~\cite{zhou2024pointad}. The first three methods derive anomaly evidence directly from the geometry of individual objects without relying on pretrained models or auxiliary training data. In contrast, PointAD combines pretrained CLIP representations with learnable text prompts optimized on auxiliary point clouds. In our evaluation, none of the four baselines requires normal training samples from the target category.

\textbf{Implementation details.} Synthetic point clouds retain the normalization applied during data generation. Real-world scans are centered, normalized by their maximum coordinate span, and aligned using PCA before sampling. For point clouds containing more than 20,000 points, we randomly subsample 20,000 points without replacement; otherwise, we retain all points. For normal estimation, we use a neighborhood radius of 0.10 and at most 30 neighbors; for FPFH computation, we use a radius of 0.25 and at most 100 neighbors. We select 1,000 FPS anchors and construct local patches with radii $\{0.024,0.054\}$. We use max pooling for all categories except Gear, for which we adopt mean pooling because max pooling amplifies descriptor differences within the normal inner bore, leading to false positives. For structural support scoring, we use $B=8$ spatial regions and average the $Q=3$ smallest distances to regions other than the region containing the query, consistent with the default setting of $\rho=0.30$. We run IntraRec on an Intel Xeon Platinum 8352V CPU using Python 3.12.13 and Open3D 0.19.0. All other parameter settings remain consistent across datasets.

\textbf{Evaluation metrics.} We assess anomaly detection performance against point-wise ground-truth labels using three metrics: AUROC, average precision (AP), and F1. For the FPFH-based method, PointAD, and IntraRec, we report the maximum F1 score across the anomaly score thresholds evaluated against the ground-truth labels. Since the implementations of region growing and PointSGRADE used in our evaluation produce binary predictions rather than continuous anomaly scores, we compute F1 directly from their native predictions and omit AUROC and AP for these two methods.

\begin{figure*}[t]
    \centering
    \includegraphics[width=\textwidth]{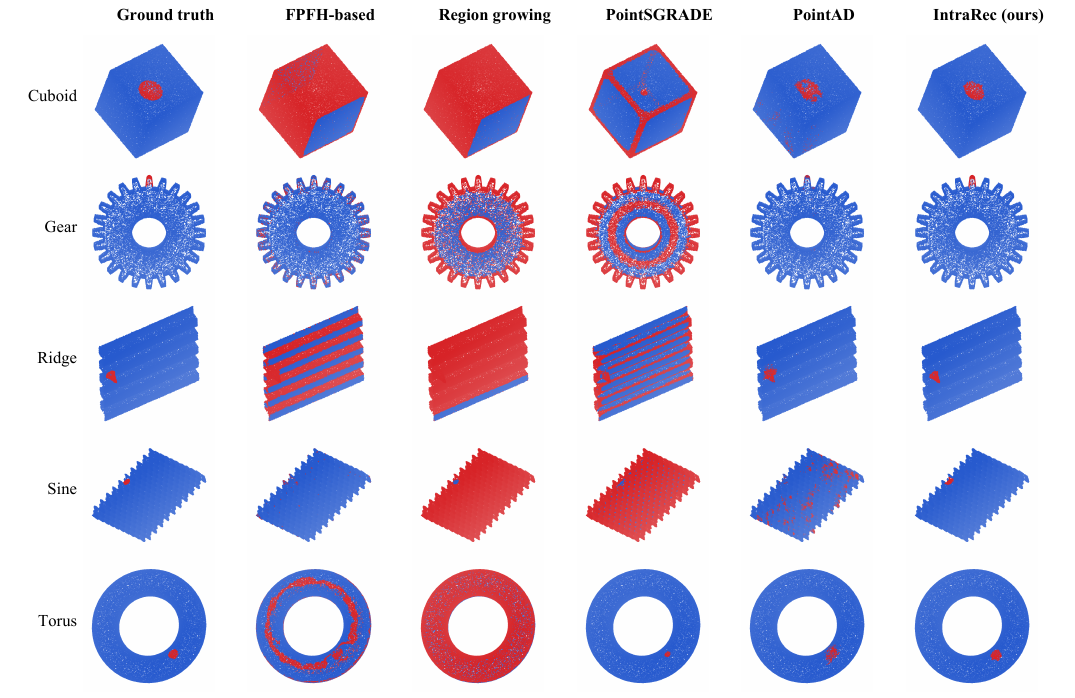}
    \caption{Anomaly localization results on five synthetic geometries. Blue and red indicate normal and anomalous points, respectively. FPFH-based, PointAD, and IntraRec are visualized using per-sample F1-max thresholds; region growing and PointSGRADE use native binary predictions.}
    \label{fig:qualitative_synthetic}
\end{figure*}

\subsection{Results on Synthetic Data}

Table~\ref{tab:synthetic_results} shows that IntraRec achieves the highest average AUROC and AP among the evaluated methods that produce continuous anomaly scores, reaching 99.37\% and 67.55\%, respectively. Compared with PointAD, IntraRec improves AUROC and AP by 11.25 and 42.81 percentage points, respectively, and increases F1-max from 32.92\% to 73.87\%. These gains support intra-instance structural recurrence as a training-free source of normal evidence.

\begin{table*}[t]
\centering
\caption{Anomaly detection on the five synthetic categories. Values are percentages. F1 denotes F1-max for FPFH-based, PointAD, and IntraRec, and native binary F1 for region growing and PointSGRADE. Bold marks the highest reported value; underlining marks the second-highest reported value. / denotes an unavailable metric. Mean is the unweighted category average.}
\label{tab:synthetic_results}
\footnotesize
\setlength{\tabcolsep}{1.4pt}
\renewcommand{\arraystretch}{1.18}
\begin{tabular*}{\textwidth}{@{\extracolsep{\fill}}l*{15}{c}@{}}
\toprule[1pt]
\multirow{2}{*}{Category} & \multicolumn{3}{c}{FPFH-based~\cite{miao2022turbine}} & \multicolumn{3}{c}{Region growing~\cite{jovancevic2017airplane}} & \multicolumn{3}{c}{PointSGRADE~\cite{tao2025pointSGRADE}} & \multicolumn{3}{c}{PointAD~\cite{zhou2024pointad}} & \multicolumn{3}{c}{IntraRec (ours)} \\
\cmidrule(lr){2-4}\cmidrule(lr){5-7}\cmidrule(lr){8-10}\cmidrule(lr){11-13}\cmidrule(lr){14-16}
 & AUROC & AP & F1 & AUROC & AP & F1 & AUROC & AP & F1 & AUROC & AP & F1 & AUROC & AP & F1 \\
\midrule
Cuboid & 48.90 & 1.09 & 3.35 & / & / & 2.80 & / & / & 4.12 & \underline{92.30} & \underline{31.06} & \underline{37.84} & \textbf{98.42} & \textbf{74.23} & \textbf{74.16} \\
Gear & \underline{70.93} & 1.37 & 3.21 & / & / & 1.51 & / & / & 2.24 & 68.14 & \underline{8.53} & \underline{12.95} & \textbf{98.75} & \textbf{47.25} & \textbf{59.87} \\
Ridge & 78.97 & 0.70 & 1.91 & / & / & 0.66 & / & / & 1.91 & \underline{99.04} & \underline{24.22} & \underline{36.89} & \textbf{99.94} & \textbf{88.84} & \textbf{85.64} \\
Sine & 15.10 & 0.40 & 2.34 & / & / & 0.17 & / & / & 0.08 & \underline{86.20} & \underline{26.32} & \underline{35.55} & \textbf{99.86} & \textbf{64.65} & \textbf{75.33} \\
Torus & 89.71 & 1.86 & 4.48 & / & / & 1.18 & / & / & \underline{64.06} & \underline{94.94} & \underline{33.56} & 41.38 & \textbf{99.91} & \textbf{62.78} & \textbf{74.37} \\
\cmidrule(lr){1-16}
Mean & 60.72 & 1.08 & 3.06 & / & / & 1.26 & / & / & 14.48 & \underline{88.12} & \underline{24.74} & \underline{32.92} & \textbf{99.37} & \textbf{67.55} & \textbf{73.87} \\
\bottomrule[1pt]
\end{tabular*}
\end{table*}

IntraRec consistently outperforms PointAD across all five synthetic categories in terms of AUROC, AP, and F1-max. Gear illustrates this advantage: PointAD achieves an AUROC of 68.14\% and an F1-max of 12.95\%, whereas IntraRec achieves 98.75\% and 59.87\%, respectively. The repeated gear teeth provide local geometric counterparts within the same object, making this category particularly consistent with the proposed definition of normality. IntraRec also improves anomaly localization on Ridge and Sine, where PointAD performs better than on Gear. PointSGRADE, which produces binary predictions, exhibits substantial performance variation across geometric categories, achieving an F1 score of 64.06\% on Torus but no more than 4.12\% on any of the other four categories.

The geometric baselines struggle to distinguish inherent geometric variations from actual anomalies. Region growing~\cite{jovancevic2017airplane} responds to variations in local normals and curvature, whereas PointSGRADE~\cite{tao2025pointSGRADE} models normal geometry using a smooth reference surface. Consequently, these methods may incorrectly identify sharp edges and repeated ridges as anomalous. The FPFH-based baseline similarly responds to regular geometric transitions. IntraRec instead compares FPFH-based patch descriptors across regions, allowing repeated edges and ridges to receive normal support.

Figure~\ref{fig:qualitative_synthetic} presents qualitative anomaly localization results.\footnote{PointAD uses the same \texttt{cookie} checkpoint in Figs.~\ref{fig:qualitative_synthetic} and~\ref{fig:qualitative_real}. The checkpoint is selected based on its average F1 score across the evaluated data.} FPFH-based analysis, region growing, and PointSGRADE incorrectly identify regular faces, tooth boundaries, or ridges as anomalous in several examples. Although PointAD successfully localizes some anomalies, it produces scattered false positives on Sine and a more spatially extensive anomaly response around the anomaly on Torus. In contrast, IntraRec concentrates anomaly predictions around the annotated anomalies, including the altered gear tooth and local geometric deviations on Ridge and Sine, while preserving the surrounding recurring structures as normal.

\subsubsection{Parameter Sensitivity}
\label{sec:synthetic_analysis}

\begin{figure*}[!t]
    \centering
    \includegraphics[width=\textwidth]{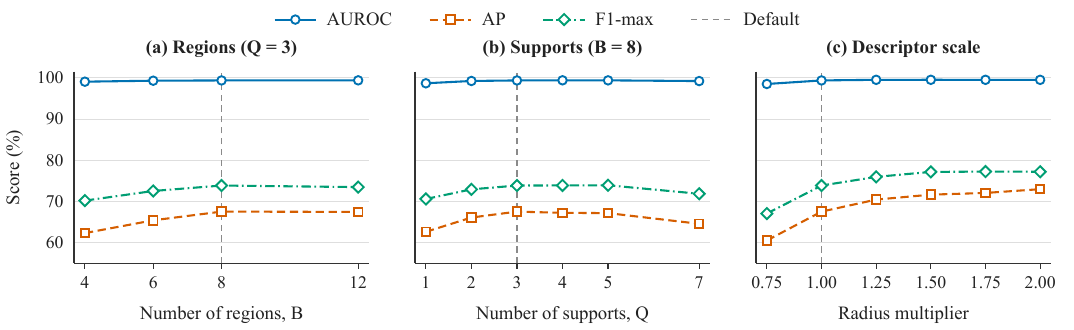}
    \caption{Parameter sensitivity analysis on all 150 synthetic objects. The curves show point-level metrics averaged across categories. (a) Region count $B$ with $Q=3$. (b) Support count $Q$ with $B=8$. (c) Six scale multipliers applied jointly to the descriptor radii $\{0.024,0.054\}$. Dashed vertical lines indicate the default settings.}
    \label{fig:sensitivity}
\end{figure*}

\textbf{Region count $B$.} Figure~\ref{fig:sensitivity} presents the sensitivity analysis on all 150 synthetic objects. We vary $B\in\{4,6,8,12\}$ while keeping the effective support count fixed at $Q=3$. Performance remains relatively stable across the tested values in the range $B=8$--12. AP decreases from 67.55\% at the default setting to 62.34\% with $B=4$. This decrease may arise because coarser partitions are more likely to place potential geometric counterparts within the same region as the query, thereby excluding them from matching.

\textbf{Support count $Q$.} We vary $Q\in\{1,2,3,4,5,7\}$ at $B=8$. In both parameter sweeps, we specify $Q$ directly to isolate the effects of partition granularity and support count. Performance remains relatively stable for $Q=3$--5. AP decreases to 62.65\% with $Q=1$, suggesting that a single supporting region provides less evidence of structural recurrence. Increasing $Q$ to 7 also reduces AP to 64.59\%, consistent with the inclusion of regions that lack close geometric counterparts.

\textbf{Descriptor scale.} We evaluate six scale multipliers ranging from 0.75 to 2.00. Macro AP increases from 60.54\% at the smallest multiplier to 72.99\% at the largest, compared with 67.55\% at the default scale. AUROC remains within 99.52--99.53\% for multipliers of 1.25--2.00, while F1-max varies only within 77.18--77.26\% for multipliers of 1.50--2.00. The effect of descriptor scale varies across geometric categories: doubling the radii increases AP on Gear from 47.25\% to 74.17\% but decreases AP on Sine from 64.65\% to 63.50\%. These results suggest that broader geometric context is more beneficial for some recurring structures than for others. We retain the original default radii for the main comparisons.

\subsubsection{Ablation Study}
\label{sec:ablation}

\begin{table}[t]
\centering
\caption{Ablation of the two RWM constraints on 150 synthetic objects. The final row corresponds to full IntraRec. All settings exclude the query patch itself and average three matching distances. Values are category averages in percent; F1 denotes per-object F1-max. Bold marks the best result.}
\label{tab:ablation_results}
\footnotesize
\setlength{\tabcolsep}{2pt}
\renewcommand{\arraystretch}{1.15}
\begin{tabular*}{\columnwidth}{@{\extracolsep{\fill}}ccccc@{}}
\toprule[1pt]
\shortstack{Exclude own\\region} & \shortstack{One match\\per region} & AUROC & AP & F1 \\
\midrule
 &  & 96.29 & 44.52 & 54.43 \\
$\checkmark$ &  & 99.00 & 65.61 & 72.62 \\
 & $\checkmark$ & 98.72 & 59.34 & 66.53 \\
$\checkmark$ & $\checkmark$ & \textbf{99.37} & \textbf{67.55} & \textbf{73.87} \\
\bottomrule[1pt]
\end{tabular*}
\end{table}
\begin{table}[t]
\centering
\caption{End-to-end latency on five synthetic objects, one per category. Values are mean $\pm$ standard deviation in seconds. Timing includes method-specific preprocessing and point-wise prediction, including rendering and back-projection for PointAD.}
\label{tab:efficiency_results}
\footnotesize
\setlength{\tabcolsep}{2pt}
\renewcommand{\arraystretch}{1.18}
\begin{tabular*}{\columnwidth}{@{\extracolsep{\fill}}lcc@{}}
\toprule[1pt]
Method & Device & End-to-end latency (s) \\
\midrule
FPFH-based~\cite{miao2022turbine} & CPU & $60.960\pm29.945$ \\
Region growing~\cite{jovancevic2017airplane} & CPU & $22.850\pm10.359$ \\
PointSGRADE~\cite{tao2025pointSGRADE} & CPU & $347.475\pm198.245$ \\
PointAD~\cite{zhou2024pointad} & CPU + RTX~4090 & $19.096\pm11.912$ \\
\midrule
IntraRec (ours) & CPU & $\mathbf{1.994\pm0.173}$ \\
\bottomrule[1pt]
\end{tabular*}
\end{table}
\begin{table*}[t]
\centering
\caption{Anomaly detection on the evaluated Forge and MulSen-AD categories. Values are percentages. F1 denotes F1-max for FPFH-based, PointAD, and IntraRec, and native binary F1 for region growing and PointSGRADE. Bold marks the highest reported value; underlining marks the second-highest reported value. / denotes an unavailable metric. Mean is the unweighted category average.}
\label{tab:real_results}
\footnotesize
\setlength{\tabcolsep}{1.4pt}
\renewcommand{\arraystretch}{1.18}
\begin{tabular*}{\textwidth}{@{\extracolsep{\fill}}ll*{15}{c}@{}}
\toprule[1pt]
\multirow{2}{*}{Dataset} & \multirow{2}{*}{Category} & \multicolumn{3}{c}{FPFH-based~\cite{miao2022turbine}} & \multicolumn{3}{c}{Region growing~\cite{jovancevic2017airplane}} & \multicolumn{3}{c}{PointSGRADE~\cite{tao2025pointSGRADE}} & \multicolumn{3}{c}{PointAD~\cite{zhou2024pointad}} & \multicolumn{3}{c}{IntraRec (ours)} \\
\cmidrule(lr){3-5}\cmidrule(lr){6-8}\cmidrule(lr){9-11}\cmidrule(lr){12-14}\cmidrule(lr){15-17}
 &  & AUROC & AP & F1 & AUROC & AP & F1 & AUROC & AP & F1 & AUROC & AP & F1 & AUROC & AP & F1 \\
\midrule
\multirow{6}{*}{Forge} & Flat Washer & 51.18 & 12.28 & 22.40 & / & / & 21.03 & / & / & 24.71 & \underline{88.59} & \underline{54.62} & \underline{58.87} & \textbf{94.94} & \textbf{63.59} & \textbf{67.28} \\
 & Hex Nut & 60.65 & 14.55 & 25.58 & / & / & 16.90 & / & / & 21.90 & \underline{76.95} & \underline{32.30} & \underline{38.95} & \textbf{83.92} & \textbf{42.20} & \textbf{49.84} \\
 & Rivet Nut & 58.53 & 13.24 & 24.11 & / & / & 22.14 & / & / & 22.85 & \textbf{89.02} & \textbf{48.87} & \textbf{53.74} & \underline{82.84} & \underline{35.41} & \underline{44.34} \\
 & Spring Washer & 47.80 & 10.66 & 21.06 & / & / & 18.68 & / & / & 17.43 & \underline{79.68} & \underline{32.69} & \underline{43.60} & \textbf{87.00} & \textbf{41.75} & \textbf{50.86} \\
 & Wing Nut & 61.41 & 14.24 & 25.48 & / & / & 19.67 & / & / & 24.90 & \underline{84.48} & \underline{39.70} & \underline{46.09} & \textbf{85.64} & \textbf{49.41} & \textbf{54.02} \\
\cmidrule(lr){2-17}
 & Mean & 55.91 & 12.99 & 23.72 & / & / & 19.68 & / & / & 22.36 & \underline{83.75} & \underline{41.63} & \underline{48.25} & \textbf{86.87} & \textbf{46.47} & \textbf{53.27} \\
\midrule
\multirow{4}{*}{MulSen-AD} & Flat Pad & 40.05 & 4.40 & 9.31 & / & / & 8.89 & / & / & 6.22 & \underline{82.53} & \underline{32.26} & \underline{37.38} & \textbf{84.15} & \textbf{34.13} & \textbf{42.93} \\
 & Nut & 43.57 & 5.98 & 12.14 & / & / & 11.40 & / & / & 16.71 & \underline{72.92} & \underline{27.00} & \underline{30.67} & \textbf{86.95} & \textbf{49.32} & \textbf{53.64} \\
 & Plastic Cylinder & 51.15 & 2.00 & 4.64 & / & / & 4.51 & / & / & 10.01 & \underline{82.64} & \textbf{28.08} & \textbf{32.89} & \textbf{84.86} & \underline{25.69} & \underline{32.58} \\
\cmidrule(lr){2-17}
 & Mean & 44.93 & 4.13 & 8.70 & / & / & 8.26 & / & / & 10.98 & \underline{79.36} & \underline{29.11} & \underline{33.64} & \textbf{85.32} & \textbf{36.38} & \textbf{43.05} \\
\bottomrule[1pt]
\end{tabular*}
\end{table*}

Table~\ref{tab:ablation_results} evaluates the individual and combined contributions of the two RWM constraints on all 150 synthetic objects. As the baseline, global nearest-neighbor matching computes the anomaly score for each query patch by averaging the feature-space distances to the three nearest patches, excluding the query patch itself, yielding an AP of 44.52\%. When applied independently, query-region exclusion and one-match-per-region selection increase AP to 65.61\% and 59.34\%, respectively. Combining both constraints in RWM further improves AP to 67.55\%, representing a gain of 23.03 percentage points over the baseline. These results demonstrate the complementary contributions of the two constraints: query-region exclusion reduces trivial local matches, while one-match-per-region selection promotes spatial diversity among the selected matches. The full IntraRec configuration achieves the highest AUROC, AP, and F1-max among the four evaluated configurations.

\subsubsection{Computational Efficiency}
\label{sec:efficiency}

We compare end-to-end latency on five fixed synthetic objects, one from each category, with one warm-up run and five timed repetitions per configuration. Each run recomputes the entire pipeline from a preloaded point cloud to point-wise predictions, including method-specific preprocessing, feature extraction, scoring or optimization, and prediction recovery. For PointAD, the pipeline includes point-cloud preparation, rendering from nine viewpoints, network inference, and back-projection to the original point cloud. File I/O, model loading, input copying, ground-truth processing, and metric computation are excluded from the timing measurements. CPU numerical libraries are restricted to a single thread, while PointAD additionally uses an RTX~4090 GPU.

Table~\ref{tab:efficiency_results} shows that IntraRec achieves the lowest mean latency of 1.994~s per object on a CPU, compared with 19.096~s for PointAD. All methods receive the same original point clouds and operate under their respective evaluation configurations.

\begin{figure*}[!t]
    \centering
    \includegraphics[width=0.95\textwidth]{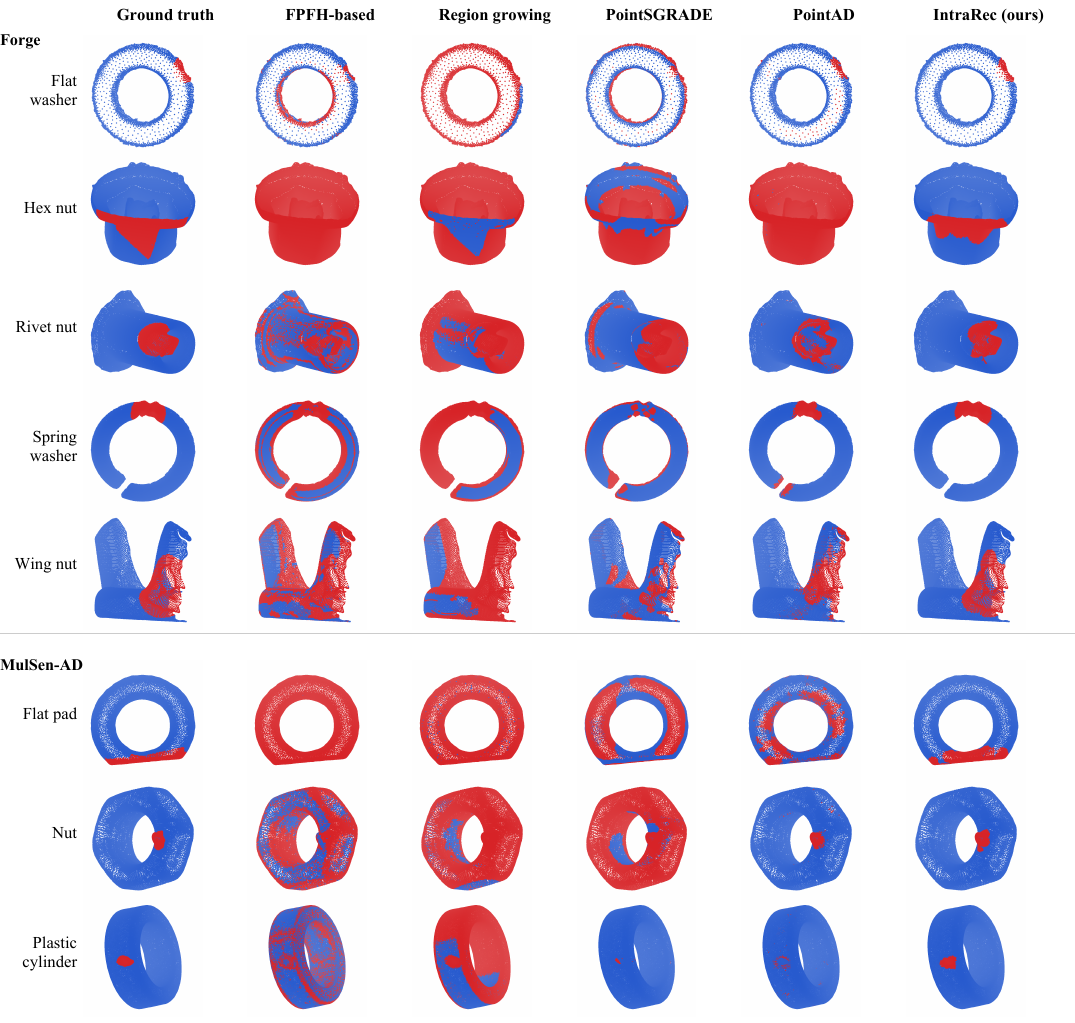}
    \caption{Anomaly localization results on Forge (top five rows) and MulSen-AD (bottom three rows). Blue and red indicate normal and anomalous points, respectively. FPFH-based, PointAD, and IntraRec are visualized using per-sample F1-max thresholds; region growing and PointSGRADE use native binary predictions.}
    \label{fig:qualitative_real}
\end{figure*}

\subsection{Results on Industrial Point Clouds}

Table~\ref{tab:real_results} shows that IntraRec also achieves the highest average AUROC and AP among the evaluated methods that produce continuous anomaly scores on both industrial datasets. On Forge, IntraRec achieves an AUROC of 86.87\% and an AP of 46.47\%, outperforming PointAD by 3.12 and 4.84 percentage points, respectively. IntraRec also achieves an F1-max of 53.27\%, compared with 48.25\% for PointAD. On MulSen-AD, IntraRec achieves 85.32\% AUROC, 36.38\% AP, and 43.05\% F1-max, surpassing PointAD across all three average metrics. These improvements over PointAD extend from synthetic geometries to scanned industrial components, suggesting that intra-instance structural recurrence provides useful evidence of normality for the industrial categories considered.

Category-level results reveal differences in performance across geometric structures. IntraRec outperforms PointAD in terms of AUROC, AP, and F1-max on four of the five Forge categories, with Rivet Nut being the exception. One possible explanation is that the spatial support constraints may exclude useful geometric counterparts. On MulSen-AD, IntraRec achieves higher AUROC than PointAD across all three categories. However, on Plastic Cylinder, IntraRec achieves a lower AP (25.69\% versus 28.08\%) and a slightly lower F1-max (32.58\% versus 32.89\%). These results indicate that improvements in AUROC do not necessarily translate into better precision--recall performance across all categories.

Figure~\ref{fig:qualitative_real} presents qualitative anomaly localization results on industrial components. The geometric baselines often incorrectly identify unaffected rims, facets, and extensive surface regions as anomalous, reflecting the difficulty of distinguishing inherent geometric structures from local anomalies. Although PointAD identifies several anomaly locations, its anomaly responses also extend across much of the Hex Nut surface and unaffected regions of Flat Pad. In the examples shown, IntraRec produces anomaly predictions that align more closely with the annotated anomalies while suppressing responses on normal surfaces. Similar surface regions around a washer and repeated facets on a nut provide internal geometric counterparts for evaluating local deviations. These observations are consistent with the proposed recurrence-based definition of normality. Although IntraRec performs worse than PointAD at the category level on Rivet Nut, it accurately localizes the anomaly in the illustrated example.
\section{Conclusion}
\label{sec:conclusion}

We have presented IntraRec, an untrained 3D anomaly detection method that characterizes normality through structural recurrence within a single industrial component. IntraRec combines multi-scale geometric descriptors with RWM, which selects at most one candidate patch from each remaining region, to obtain spatially diverse support for anomaly scoring. Experimental results on synthetic and real-world point clouds suggest that intra-instance structural recurrence provides useful evidence of normality for industrial inspection. By eliminating the need for pretrained models and additional normal or anomalous training data, IntraRec offers practical value for cold-start inspection and small-batch manufacturing. Although recurring local structures are common in industrial components, IntraRec relies on sufficient intra-instance structural recurrence and is therefore not directly applicable to arbitrary geometries. Future work will investigate alternative sources of geometric evidence to relax this assumption and extend untrained 3D anomaly detection to more general industrial geometries.

\begin{nomenclature}
\entry{$\mathcal{A}$}{Set of patch anchors.}
\entry{$A_m$}{Anomaly score of patch $m$.}
\entry{$B$}{Number of spatial support regions.}
\entry{$L$}{Number of descriptor scales.}
\entry{$M$}{Number of patch anchors.}
\entry{$N,N_w$}{Numbers of input and working points, respectively.}
\entry{$\mathcal{P}$}{Input point cloud.}
\entry{$\hat{\mathcal{P}}$}{Full-resolution normalized point cloud in the common coordinate frame.}
\entry{$\tilde{\mathcal{P}}$}{Working point cloud after optional downsampling.}
\entry{$Q$}{Number of regional matching distances retained for scoring.}
\entry{$S(p_i)$}{Final anomaly score at input point $p_i$.}
\entry{$d_m^{(b)}$}{Feature-space distance from patch $m$ to the nearest patch in region $b$.}
\entry{$f_m$}{Normalized multi-scale descriptor of patch $m$.}
\entry{$r_\ell$}{Patch radius at scale $\ell$.}
\entry{$r_{\mathrm{map}}$}{Score propagation radius.}
\entry{$s,\bar{s}$}{Propagated and instance-wise min--max-normalized scores on working points, respectively.}
\entry{$s_{\mathrm{span}}$}{Maximum coordinate span of the input point cloud.}
\entry{$\epsilon$}{Numerical stability constant.}
\entry{$\mu$}{Centroid of the input point cloud.}
\entry{$\rho$}{Support-retention fraction parameter.}
\end{nomenclature}

\bibliographystyle{asmems4}
\bibliography{references/references}

\end{document}